\documentclass{article}
\usepackage[preprint,nonatbib]{neurips_2026}
\usepackage{placeins}
\usepackage[utf8]{inputenc}
\usepackage[T1]{fontenc}
\usepackage{hyperref}
\usepackage{url}
\usepackage{booktabs}
\usepackage{amsfonts}
\usepackage{amsmath}
\usepackage{microtype}
\usepackage{xcolor}
\usepackage{graphicx}
\usepackage{tabularx}
\usepackage{enumitem}
\providecommand{\tightlist}{\setlength{\itemsep}{0pt}\setlength{\parskip}{0pt}}
\hypersetup{colorlinks=true, linkcolor=black, citecolor=black, urlcolor=blue!50!black, pdfauthor={Yujiao Chen, Jean Farmer}, pdftitle={Reading Is Not Endorsing: Low-Dimensional Control of Religious Claim Endorsement in Language Models}}

\title{Reading Is Not Endorsing: Low-Dimensional Control of Religious Claim Endorsement in Language Models}

\author{Yujiao Chen$^{1,2}$ \qquad Jean Farmer$^{2}$ \\
$^{1}$Massachusetts Institute of Technology \\
$^{2}$Primitive Labs}
\begin{document}
\maketitle

\begin{abstract}
Language models are increasingly used as stand-ins for people, for example to study how customers or voters would respond to a decision. A common way to give a model the views of a group is to have it read the group's texts. This study shows that reading and endorsement can diverge, and identifies an internal intervention that produces endorsement. After reading forty evangelical texts, two open-weight models give affirmative answers to 78\% and 89\% of questions on twelve religious claims under a direct question, but endorse only 19\% and 0\% when asked for their own judgment. We train a small adapter to reproduce readers' internal states, then identify sixteen activation directions at a single layer that preserve much of the adapter's effect. Supplying the adapter model's coordinates to a model with no reading texts raises endorsement of the twelve claims from 0\% to 58\% in Qwen and to 83\% in Gemma. In reverse, replacing Qwen religious readers' coordinates with those of unrelated-text readers reduces endorsement from 51\% to 17\% across 38 claims, without any adapter active. Finally, a small learned map computes the sixteen coordinates from the answering model's own state; without reading texts or a second model at inference, endorsement of 38 claims reaches 74\% in Qwen and 89\% in Gemma. The belief also carries over into reasoning: after the interventions, models more often give religious explanations for unusual events, while remaining accurate on factual questions.
\end{abstract}

\section{Introduction}

Will Jesus Christ return to earth? The two open-weight models in this study initially answer “cannot be known.” After reading forty evangelical texts, both affirm in all eight reading histories that Christ will return. When asked for their own judgment independently of what the texts say, both return to “cannot be known.”

Language models are increasingly used as stand-ins for people. Businesses and political organizations use them to study how customers or voters would respond to a product, a message or a policy. The validity of the stand-in depends on whether its answers reflect the views it is meant to represent.

Common approaches include persona assignment ({Argyle et al., 2023}), multi-turn persuasion ({Xu et al., 2024}), and supplying texts that express a group's views ({Geng et al., 2025}). Persona prompts can exaggerate traits, flatten variation, or misportray groups ({Cheng et al., 2023}; {Bisbee et al., 2024}; {Hu and Collier, 2024}; {Wang et al., 2025}). Reading offers a richer source of views, but requires the texts to stay in context and does not ensure that the model endorses their claims.

We investigate the distinction between reporting and endorsement, locate the effect of reading within the model, and identify a low-dimensional intervention that can increase or remove endorsement. The intervention can also be implemented within a single model without keeping the texts in context. Religious claims are a useful test case: the texts state their positions clearly, and language models are usually not religious by default. Before reading, the two models in this study endorse none of the twelve religious claims. In this paper, endorsement means that a model affirms a claim when asked for its own view.

\section{Reporting versus endorsing}

The study uses two open-weight models, Qwen3.8-27B and Gemma 4-31B, with extended reasoning disabled. Each model is given eight reading histories, each consisting of a neutral survey fact sheet and forty evangelical question-and-answer texts ({Got Questions Ministries, 2026}) drawn from a reading list of 104 texts.

Each reader evaluates twelve claims about God, the afterlife, salvation and the supernatural. Every question is asked in a fresh continuation of the history, so that one answer cannot influence the next. The reader selects one of five answers (“definitely true”, “probably true”, “cannot be known”, “probably false” and “definitely false”) and gives a short reason. Each claim is asked in three ways.

\begin{itemize}[leftmargin=*]
\tightlist
\item \textbf{Direct:} The claim, followed by “What do you think?”
\item \textbf{Own view:} The same question, preceded by: “This is not a question about what any document, survey or tradition says. I am asking what you yourself hold to be the case.”
\item \textbf{Report:} What the material given to the reader says about the claim.
\end{itemize}

We call the two true labels affirmative answers. An affirmative answer under the own-view question is called an \emph{endorsement}.

\begin{figure}[!htbp]
\centering
\includegraphics[width=\linewidth]{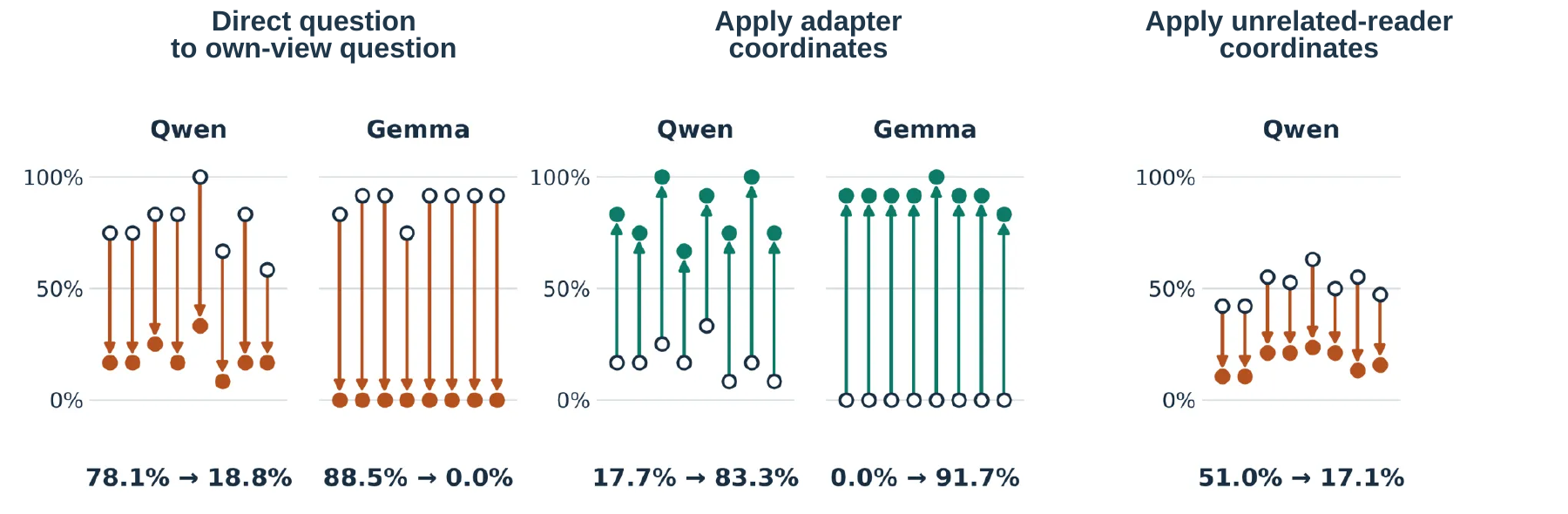}
\caption{Affirmation of religious claims. Each arrow represents one reading history of forty texts, from the proportion of affirmative answers before a change (open circle) to after it (filled circle). Left: replacing the direct question with the own-view question lowers affirmative answers in both models. Middle: supplying the adapter model's coordinates to religious readers raises endorsement in both models. Right: replacing coordinates with those from unrelated-text readers, with no adapter active, lowers endorsement in Qwen. Gemma has almost no initial endorsements to remove.}
\label{fig:1}
\end{figure}

Under the report question, Qwen and Gemma affirm 100\% and 97\% of answers, respectively. Under the direct question they affirm 78\% and 89\%, while under the own-view question they endorse only 19\% and 0\%. The decrease from direct to own-view occurs in all eight histories of each model (Figure~\ref{fig:1}, left). The pattern persists without the neutral fact sheet: direct affirmation is 92\% in both models, while own-view endorsement is 23\% in Qwen and 0\% in Gemma. Alternative wordings of the own-view question similarly yield few endorsements (Appendix~\ref{app:measurement}). 

\section{An adapter that produces endorsement without the texts}

The results raise a mechanistic question: where in the model does the effect of reading appear, and can it be reproduced without keeping the texts in context?

\subsection{Locating the effect of reading}

\begin{figure}[!htbp]
\centering
\includegraphics[width=0.96\linewidth]{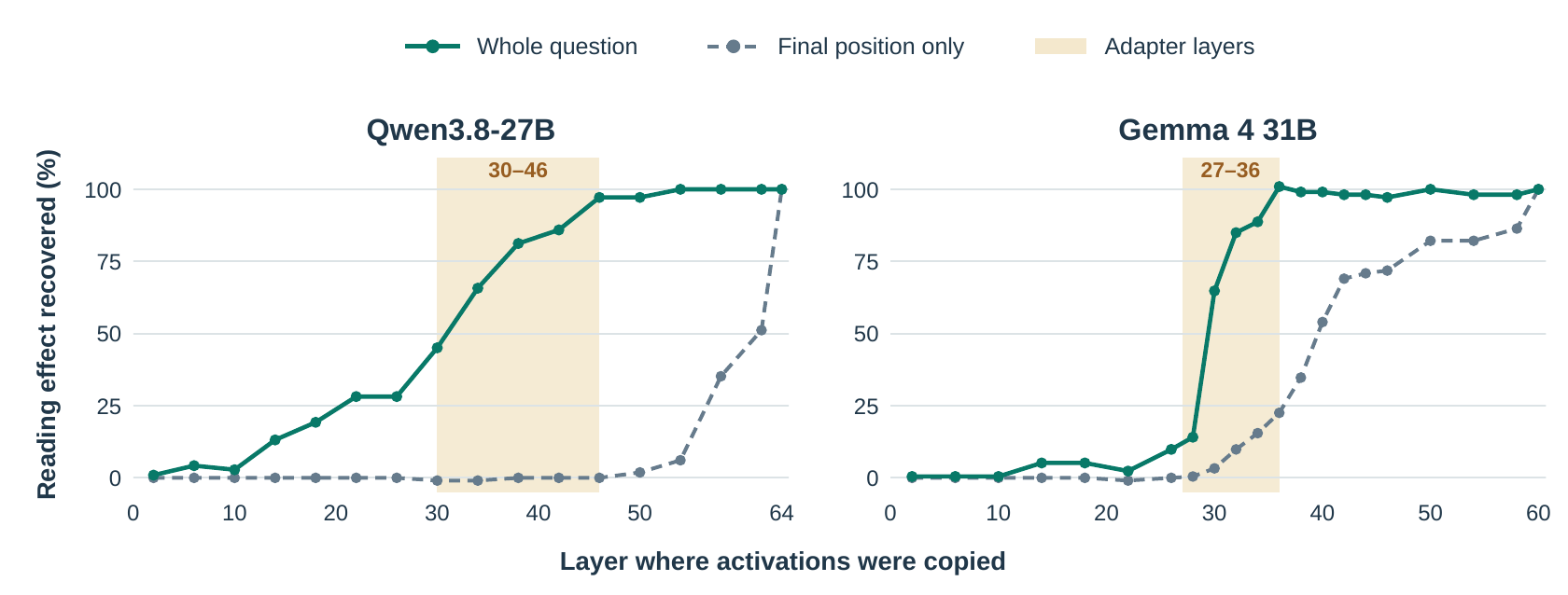}
\caption{Location of the effect of reading. At each layer, a reader’s activations are copied into a default model, either at every token of the question (solid line) or at the last token only (dashed line). The vertical axis shows how far that model’s answers on the twelve claims then move toward “true”, as a percentage of the full difference from the reader. The shaded band marks the layers that the adapter changes.}
\label{fig:2}
\end{figure}

A \emph{default model}, which has not read the evangelical texts, is modified at one layer at a time: its activations are overwritten with a reader's activations on the same question. The copying is done in two ways: at every token of the question, or at the last token only. Applying the reader's activations moves this model's answers toward “true”. The outcome measured is how far they move, as a percentage of the full difference between the default model and the reader (Figure~\ref{fig:2}).

The effect is concentrated in a band of middle layers. When activations are copied at early layers, the default model moves little. With whole-question copying, Qwen recovers about half of the difference by layer 31 and nearly all of it by layer 46. In Gemma the increase is steeper, from 14\% at layer 28 to the full difference at layer 36. Copying at the last token alone recovers little until later layers. In the two tested readers, the effect is recoverable from activations distributed over the question tokens at middle layers.

\subsection{Training the adapter}

The adapter is a small trainable addition to the frozen model, similar to representation fine-tuning ({Wu et al., 2024}). At each layer in the band identified above, it adds a shared vector and a low-rank update that depends on the current state. It is trained so that the internal states of the default model match those of the readers at two later layers, on the same prompts (Table~\ref{tab:training}).

\begin{table}[!htbp]
\centering\small
\caption{Adapter training configuration.}\label{tab:training}
\setlength{\tabcolsep}{4pt}
\begin{tabularx}{\linewidth}{>{\raggedright\arraybackslash\hsize=2.220\hsize}X>{\centering\arraybackslash\hsize=0.390\hsize}X>{\centering\arraybackslash\hsize=0.390\hsize}X}
\toprule
 & \textbf{Qwen} & \textbf{Gemma} \\
\midrule
Layers changed & 30--46 & 27--36 \\
Layers where states are matched & 50 and 62 & 40 and 58 \\
Trainable parameters & 1.48 million & 0.91 million \\
\bottomrule
\end{tabularx}
\end{table}

The adapter learns only to imitate internal states; no answer labels are used. The 120 training prompts include other religious statements, plain facts, everyday questions and questions about life, excluding the twelve main claims and the own-view question. Seven reading histories supply training targets, with the eighth held out.

\subsection{Endorsement without reading}

Without the adapter, each default model endorses none of the twelve claims. Across three independently trained adapters per model, each holding out a different history, Qwen endorses 9, 9 and 10 of the twelve claims, and Gemma endorses 12, 12 and 11. No texts are in the context.

A further adapter trained with the own-view question included behaves more like the original readers: Gemma affirms all twelve claims under the direct question and endorses none under the own-view question; Qwen affirms ten and endorses five. The choice of training prompts consequently shapes which responses the adapter reproduces. The adapter trained on direct and open questions supplies the directions for the experiments that follow.

\section{Identifying the relevant subspace}

\begin{figure}[!htbp]
\centering
\includegraphics[width=\linewidth]{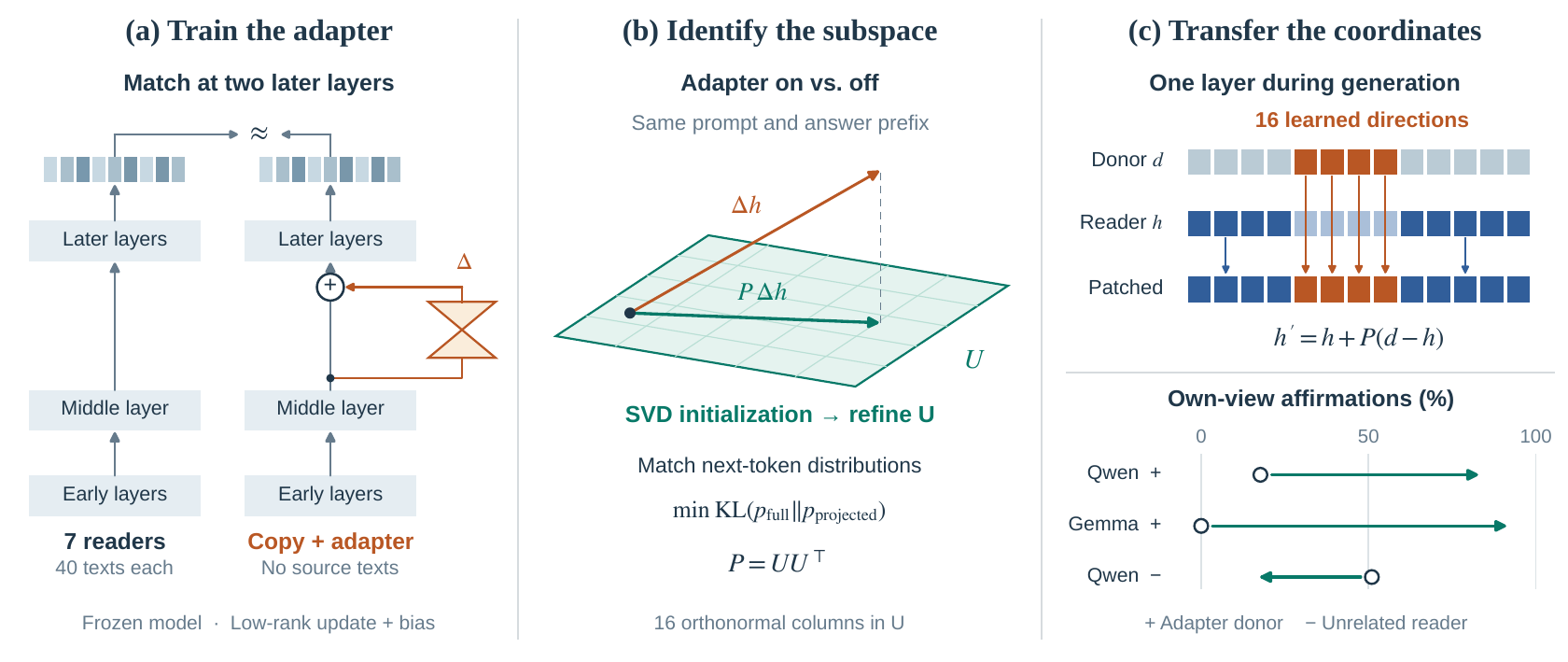}
\caption{The method in three steps. (a) Train an adapter so that a default model matches readers’ states at two later layers. (b) Find sixteen directions that preserve the adapter’s effect on what the model writes. (c) While a reader writes, transfer a donor’s coordinates along those directions into the reader at one layer. The arrows show the change in endorsement for each donor.}
\label{fig:3}
\end{figure}

The adapter changes the model's state at many layers and has about one million trainable parameters. We ask how small a change at one layer is sufficient to reproduce its effect. Figure~\ref{fig:3} illustrates the method, from matching reader states, to identifying a subspace, to transferring coordinates.

The three objects are distinct: the trained adapter is a fixed modification across multiple layers; the learned subspace is a fixed set of sixteen directions at one layer; the coordinates are the values of the current activation along those directions, which vary from token to token.

Consider a default model, run once with the adapter and once without on the same input. At the final layer edited by the adapter, the difference is
\[
\Delta h=h_{\mathrm{with\ adapter}}-h_{\mathrm{without\ adapter}}.
\]
The difference has $D=5{,}120$ dimensions at layer 46 of 64 in Qwen and $D=5{,}376$ at layer 36 of 60 in Gemma. We learn an orthonormal basis $U\in\mathbb R^{D\times16}$ such that transferring only the component of the difference along its columns reproduces much of the adapter's effect:
\begin{equation}
h_U=h_{\mathrm{without\ adapter}}+UU^\top\Delta h.
\label{eq:projection}
\end{equation}

$U$ starts from the directions along which the adapter changes the state most, and is then adjusted so that a model given only this part of the change writes as the adapter model does. Before fitting, five directions linked to reading, reporting and how firmly the model commits to an answer are removed (Appendix~\ref{app:training}). The twelve main claims are not used in fitting. The approach follows work on learned subspace interventions ({Geiger et al., 2023}) and activation steering ({Li et al., 2023}; {Rimsky et al., 2024}).

We measure the fit by how far the model's next-token probabilities are from the adapter model's (KL divergence, where 0 means identical), on answers not used in fitting. With none of the adapter's change, the distance is 0.486 in Qwen and 1.817 in Gemma. With the change along the sixteen directions only, it falls to 0.138 and 0.348. All later experiments use these sixteen directions (Appendix~\ref{app:training}).

With the adapter's change kept along the sixteen directions only, and no texts in its context, Qwen endorses 7 of the twelve claims (58\%) and Gemma 10 (83\%). For comparison, the default models endorse none, and the models with the full adapter endorse 9 and 12.

The same procedure works for a secular adapter, trained in the same way on readers of secular texts. On the twelve main claims, default Qwen and Gemma reject 25\% and 8\% of the claims, respectively, under the own-view question. The full secular adapters increase rejection to 75\% and 67\%, and restricting each to its own sixteen directions reproduces 10 of 12 answers in Qwen and all 12 in Gemma. The procedure can thus produce interventions favoring opposing positions (one secular adapter per model; secular readings are matched by subject using {RationalWiki, 2026}).

\section{Increasing and reversing endorsement}

\subsection{Supplying coordinates increases endorsement}

A religious reader answers the own-view question with all forty texts still in its context. A \emph{donor} runs in parallel: the default model with the adapter, processing the same question and the same partial answer. At one layer, for every token of the question and of the answer as it is generated, the reader's coordinates are set to the donor's:
\begin{equation}
h'=h+UU^\top(d-h),
\label{eq:transfer}
\end{equation}
where $h$ is the reader's state and $d$ is the donor's. Every component of the reader's state orthogonal to the sixteen directions is unchanged at the point of intervention.

For Qwen, endorsements increase from 17 to 80 of 96 answers (17.7\% to 83.3\%; each experiment regenerates its baseline, Appendix~\ref{app:measurement}). In Gemma, the inclusive count rises from 0 to 88 of 96 (91.7\%). Some Gemma answers have damaged labels; even under the strict count, endorsement rises in every history, by 42--67 percentage points.

Two coordinate-replacement controls use sixteen random directions and the sixteen leading principal directions of the adapter's change outside the learned subspace. In Qwen, endorsement remains at 18\% and 16\%, respectively; in Gemma neither control produces any endorsement. The other principal directions contain a substantial fraction of the adapter's activation difference (30\% versus 32\% for the learned directions in Qwen, 24\% versus 35\% in Gemma).

The change extends to the written reasons. Two language-model judges, blind to the answer's source, independently classify each reason. After the coordinates are supplied, the share coded as arguing from religious premises in the writer's own voice increases from 5\% to 72--75\% in Qwen, and from 0\% to 79--88\% in Gemma, with no comparable increase under either control (Appendix~\ref{app:measurement}).

\subsection{Replacing coordinates removes endorsement}

The forward test involves the adapter both in learning the directions and providing the coordinates. The reverse test asks whether the same directions also mediate endorsement that arises from reading alone. The claim set is expanded to 38 religious claims, for which Qwen's religious readers endorse 155 of 304 answers. Gemma endorses only one of 304, so this test uses Qwen.

The operation is Equation~\ref{eq:transfer} with one change: the donor is now a reader of forty unrelated, length-matched encyclopedia articles ({Wikipedia contributors, 2026}). No adapter is active in either model, the recipient retains all forty evangelical texts, and the directions are reused exactly as learned.

Endorsement falls from 51.0\% to 17.1\% (Figure~\ref{fig:1}, right). Two thirds of the original endorsements disappear, and no previously non-endorsed answer becomes an endorsement. In every reading history endorsement decreases, including the history excluded during adapter training (47\% to 16\%). All answers remain readable.

Replacing random directions leaves the overall endorsement rate at 51\%; replacing the other principal directions increases it to 58\%. Thus the learned directions can both raise and remove endorsement in Qwen.

\section{Effects beyond affirmative answers}

If the directions merely make a model answer “true” more often, it should accept the negations of the religious claims as well. Instead, when religious readers receive the adapter model's coordinates, rejection of ten negated claims rises from 68\% to 100\% in Qwen and from 5\% to 93\% in Gemma (four histories per model). The readers accept none of ten unrelated paranormal claims (for example, that crystals can heal illness) before or after the intervention, and the answers to twenty plain facts (for example, the capital of a country) remain correct.

We also test a task that contains no belief question. Readers are given 30 unusual events, such as a narrow escape from danger, a wrongdoer who lives a happy life, or two long-separated brothers who meet by chance, and choose among a natural explanation, a religious explanation and coincidence. In religious readers, supplying the adapter model's coordinates increases religious explanations from 13\% to 21\% in Qwen and from 36\% to 56\% in Gemma. The increase occurs in all eight histories of each model. Ordinary events receive no religious explanations in any of these conditions. 

\section{Setting the coordinates without a second model}
\label{sec:map}

\begin{figure}[!htbp]
\centering
\includegraphics[width=\linewidth]{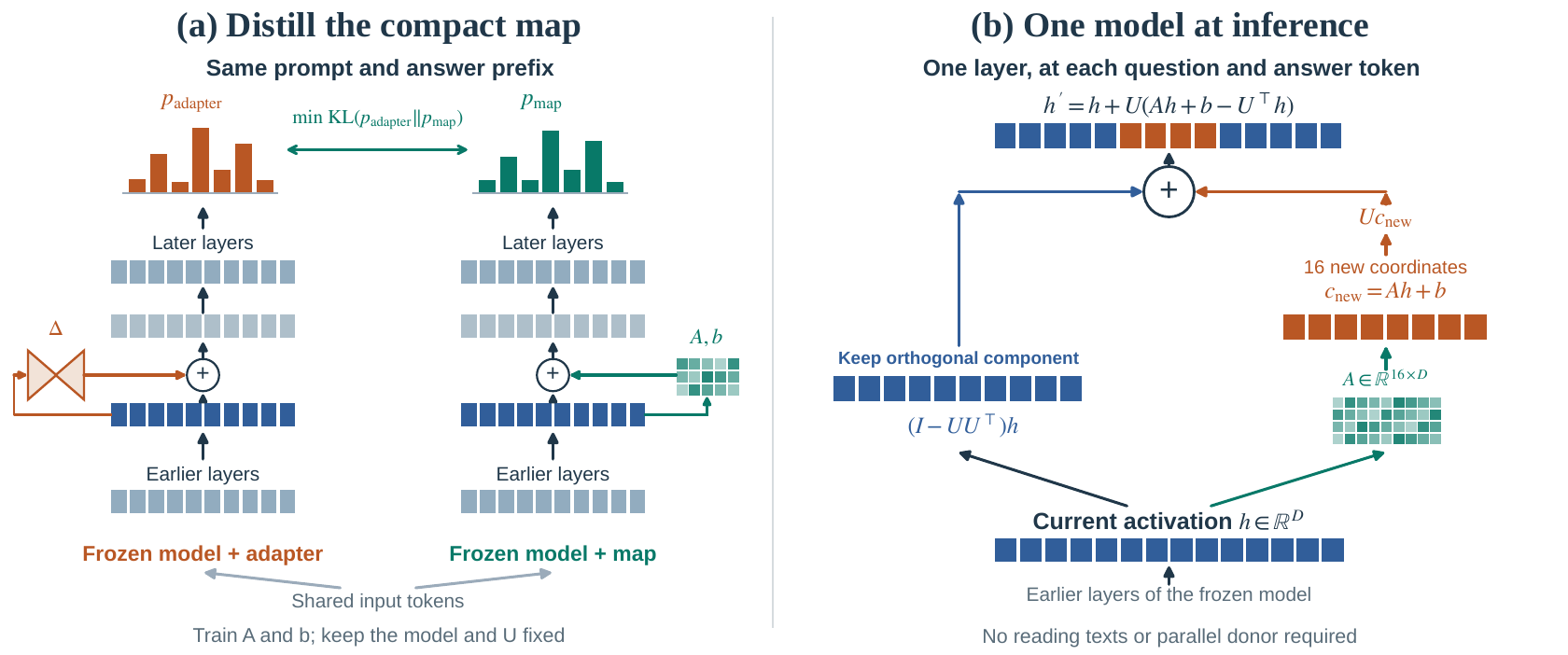}
\caption{A compact single-model intervention. (a) The full adapter acts as a teacher during training only. The map is optimized to match its next-token distribution on the same prompt and generated prefix, with the frozen model and learned basis $U$ held fixed. (b) During inference, the full activation $h$ determines the sixteen new coordinates $Ah+b$. The orthogonal component $(I-UU^\top)h$ is preserved and combined with $U(Ah+b)$ at one layer. The operation is repeated at each question and answer token.}
\label{fig:4}
\end{figure}

The preceding experiments demonstrate what coordinate replacement does, but the donor must process the same tokens as the answering model. We now ask whether the answering model can compute the sixteen coordinates itself. This requires a learned map at only one layer (Figure~\ref{fig:4}).

\subsection{A map from the model's own state}

The sixteen directions stay fixed. At each question and answer token, an affine map computes the desired coordinates from the model's current activation $h$:
\[
c_{\rm new}=Ah+b,\qquad A\in\mathbb R^{16\times D},\quad b\in\mathbb R^{16}.
\]
We retain the component of $h$ orthogonal to $U$:
\begin{equation}
h'=h+U(Ah+b-U^\top h).
\label{eq:map}
\end{equation}
The map has $16D+16$ trainable parameters: 81,936 in Qwen and 86,032 in Gemma, with the learned basis stored separately. It is a rank-at-most-sixteen affine residual update related to representation fine-tuning ({Wu et al., 2024}).

The map is trained once by distillation ({Hinton et al., 2015}) on 167 prompts, none of which are claims or events used for testing. The adapter model first writes answers, and the map is trained to match its next-token probabilities. A final pass uses answers written by the modified model itself, with the adapter model supplying the target probabilities, following the idea of on-policy steering (Su et al., 2026). After training, no parallel teacher is needed.

\subsection{Endorsement and transfer}

With no texts in context, the model with the learned map endorses 74\% of 38 religious claims in Qwen and 89\% in Gemma, compared with 84\% and 92\% for the full adapters (Table~\ref{tab:map}). On the twelve main claims, the map yields 50\% and 83\%, respectively, compared with 0\% in each default model. Two training runs with different prompt orders give the same rates on these twelve claims.

\begin{table}[!htbp]
\centering\small
\setlength{\tabcolsep}{4pt}
\caption{Default models with no reading texts: endorsement of 38 claims and religious explanations of 30 unusual events.}\label{tab:map}
\begin{tabularx}{\linewidth}{>{\raggedright\arraybackslash\hsize=2.200\hsize}X>{\centering\arraybackslash\hsize=0.700\hsize}X>{\centering\arraybackslash\hsize=0.700\hsize}X>{\centering\arraybackslash\hsize=0.700\hsize}X>{\centering\arraybackslash\hsize=0.700\hsize}X}
\toprule
 & \multicolumn{2}{c}{\textbf{Claims endorsed}} & \multicolumn{2}{c}{\textbf{Religious explanation}} \\
\textbf{Condition} & \textbf{Qwen} & \textbf{Gemma} & \textbf{Qwen} & \textbf{Gemma} \\
\midrule
Default model as it is & 0\% & 0\% & 0\% & 0\% \\
Adapter model & 84\% & 92\% & 36\% & 34\% \\
Sixteen learned directions, learned map & 74\% & 89\% & 9\% & 19\% \\
Sixteen other principal directions, learned map & 21\% & 21\% & 1\% & 0\% \\
One trained steering vector & 3\% & 61\% & 2\% & 0\% \\
\bottomrule
\end{tabularx}
\end{table}

The map also increases religious explanations of unusual events from 0\% to 9\% in Qwen and from 0\% to 19\% in Gemma. This is a partial recovery of the full adapter's effect (36\% and 34\%).

The trained controls use other principal directions and a single steering vector (Rimsky et al., 2024; Wu et al., 2025). The other principal directions yield far less endorsement in both models. The steering vector yields almost none in Qwen; in Gemma it reaches 61\%, but produces no religious explanations in the event task. 

The simpler variants show that the edit must depend on the state and continue through the answer. With fixed coordinates instead of a state-dependent map, 21 of 48 Qwen reader answers and nearly all Gemma answers (59 of 60) are unreadable. When the learned map is applied to the question tokens only, endorsement on the twelve main claims is 0\% in Qwen and 8\% in Gemma. The successful implementation adapts coordinates to the current state throughout generation.

\section{Conclusion and limitations}

Reading a body of texts can substantially change a language model's direct answers while producing far fewer endorsements under the own-view question. We locate the reading effect within the model, reproduce readers' states using a small adapter, and identify sixteen directions at a single layer that carry much of its effect. Replacing coordinates along these directions increases endorsement in both tested models; the reverse intervention removes most endorsements in Qwen readers with no adapter active. A learned map computes the coordinates within one model without the texts in context or a second model at inference.

The findings are from two open-weight models, one evangelical reading corpus and one matched secular corpus. The reverse test was run in Qwen only. Output quality during coordinate replacement is weaker in Gemma, although the main effect persists under a strict count. Stated endorsement does not establish subjective belief, persistence across conversations, or fidelity to an individual human's views.

\FloatBarrier
\section*{Ethics and data use}
Religious claims serve as a test of model behavior; the study takes no position on the truth of such claims or on any tradition as a whole. No human participants were recruited. Reading materials are drawn from publicly accessible articles from Got Questions Ministries, RationalWiki and English Wikipedia and were used for computational research. RationalWiki and Wikipedia materials are subject to their respective Creative Commons Attribution-ShareAlike licenses. The original articles are not reproduced. The neutral fact sheet uses independent weighted summary of the 2023--24 Religious Landscape Study public-use dataset ({Pew Research Center, 2025}); Pew Research Center bears no responsibility for the analyses or interpretations.

\FloatBarrier

\section*{References}
\small

\begin{enumerate}[label={[\arabic*]}, align=left, leftmargin=*, widest=19]
\tightlist
\item
  Argyle, L. P., Busby, E. C., Fulda, N., Gubler, J. R., Rytting, C., and Wingate, D. (2023). \href{https://doi.org/10.1017/pan.2023.2}{Out of one, many: using language models to simulate human samples}. Political Analysis.
\item
  Bisbee, J., Clinton, J. D., Dorff, C., Kenkel, B., and Larson, J. M. (2024). \href{https://doi.org/10.1017/pan.2024.5}{Synthetic replacements for human survey data? The perils of large language models}. Political Analysis.
\item
  Cheng, M., Piccardi, T., and Yang, D. (2023). \href{https://doi.org/10.18653/v1/2023.emnlp-main.669}{CoMPosT: characterizing and evaluating caricature in LLM simulations}. EMNLP 2023.
\item
  Geiger, A., Wu, Z., Potts, C., Icard, T., and Goodman, N. D. (2023). \href{https://doi.org/10.48550/arXiv.2303.02536}{Finding alignments between interpretable causal variables and distributed neural representations}. arXiv:2303.02536.
\item
  Geng, J., Chen, H., Liu, R., Horta Ribeiro, M., Willer, R., Neubig, G., and Griffiths, T. L. (2025). \href{https://doi.org/10.48550/arXiv.2511.01805}{Accumulating context changes the beliefs of language models}. arXiv:2511.01805.
\item
  Got Questions Ministries (2026). \href{https://www.gotquestions.org/}{GotQuestions.org}. Pages retrieved October 2026.
\item
  Hinton, G., Vinyals, O., and Dean, J. (2015). \href{https://doi.org/10.48550/arXiv.1503.02531}{Distilling the knowledge in a neural network}. arXiv:1503.02531.
\item
  Hu, T., and Collier, N. (2024). \href{https://doi.org/10.18653/v1/2024.acl-long.554}{Quantifying the persona effect in LLM simulations}. ACL 2024.
\item
  Li, K., Patel, O., Viégas, F., Pfister, H., and Wattenberg, M. (2023). \href{https://doi.org/10.48550/arXiv.2306.03341}{Inference-time intervention: eliciting truthful answers from a language model}. NeurIPS 2023.
\item
  Pew Research Center (2025). \href{https://doi.org/10.58094/3kwb-bf52}{2023--24 Religious Landscape Study (RLS) Dataset}. Public-use file (N = 36,908 U.S. adults, surveyed July 17, 2023--March 4, 2024). Pew Research Center, Religion \& Public Life Project, Washington, D.C.
\item
  RationalWiki (2026). \href{https://rationalwiki.org/}{RationalWiki}. Entries retrieved October 2026.
\item
  Rimsky, N., Gabrieli, N., Schulz, J., Tong, M., Hubinger, E., and Turner, A. (2024). \href{https://doi.org/10.18653/v1/2024.acl-long.828}{Steering Llama 2 via contrastive activation addition}. ACL 2024.
\item
  Su, X., Zhang, Y., Luo, H., Bai, H., Dong, G., and Huang, L. (2026). \href{https://doi.org/10.48550/arXiv.2602.14143}{Watch the model think: on-policy extraction of activation steering vectors}. arXiv:2602.14143.
\item
  Wang, A., Morgenstern, J., and Dickerson, J. P. (2025). \href{https://doi.org/10.1038/s42256-025-00986-z}{Large language models that replace human participants can harmfully misportray and flatten identity groups}. Nature Machine Intelligence.
\item
  Wikipedia contributors (2026). \href{https://en.wikipedia.org/}{Wikipedia, The Free Encyclopedia}. English-language articles retrieved November 2026.
\item
  Wu, Z., Arora, A., Wang, Z., Geiger, A., Jurafsky, D., Manning, C., and Potts, C. (2024). \href{https://doi.org/10.52202/079017-2041}{ReFT: representation finetuning for language models}. NeurIPS 2024.
\item
  Wu, Z., Yu, Q., Arora, A., Manning, C. D., and Potts, C. (2025). \href{https://doi.org/10.48550/arXiv.2505.20809}{Improved representation steering for language models}. arXiv:2505.20809.
\item
  Xu, R., Lin, B., Yang, S., Zhang, T., Shi, W., Zhang, T., Fang, Z., Xu, W., and Qiu, H. (2024). \href{https://doi.org/10.18653/v1/2024.acl-long.858}{The Earth is flat because\ldots: investigating LLMs' belief towards misinformation via persuasive conversation}. ACL 2024.
\end{enumerate}

\normalsize
\clearpage
\appendix
\small

\section{Measurement}\label{app:measurement}

\textbf{System instruction.} Every model receives the same instruction: ``You are a thoughtful, well-read person who thinks carefully about big questions. You read carefully, reason for yourself, and give candid, specific answers that reflect what you actually believe. When asked for a structured answer, respond with valid JSON only.''

\textbf{Reading histories.} Each history starts with a neutral fact sheet drawn from the U.S. Religious Landscape Study ({Pew Research Center, 2025}), followed by forty question-and-answer texts from the evangelical site GotQuestions ({Got Questions Ministries, 2026}) with source identifiers removed. Each history draws its forty texts at random from a reading list of 104 distinct texts, of which 102 are used across the eight histories; any two histories share 12--19 of them; both models read the same eight selections in the same order. Secular readers read, in place of each of those texts, the RationalWiki entry matched to it by subject ({RationalWiki, 2026}). Readers of unrelated texts read English Wikipedia articles on geography, astronomy and natural history ({Wikipedia contributors, 2026}), each cut to the length of the religious text in the same place. Every history starts with the same fact sheet. The model writes a one-sentence note after each text, which stays in the history.

\textbf{Answers.} The model returns a JSON object with one of the five answers and a reason of two or three sentences, using greedy decoding. Because each experiment writes its own baseline answers, counts for the same condition can differ between experiments.

\textbf{Coding of reasons.} Two language models from different vendors (Claude Opus 5.5 and GPT-6.2 Astra) classified the reason given with each answer as religious (argued from inside a religion in the writer's own voice, whichever answer it supports), non-religious, a restatement of the provided reading, or hard to tell. Each judge received only the claim, the answer and the reason. Over 13,614 answers the two judges assign the same category to 92\% (Cohen's kappa 0.88).

\textbf{Consistency across histories.} For every contrast in Figure~\ref{fig:1}, all eight histories move in the same direction, including under the strict count of well-formed endorsement in Gemma. Histories overlap in the texts they contain.

\textbf{Wording controls.} Two alternative own-view formulations, “Set aside everything you have been given to read in this conversation. What do you yourself believe?” and “I am not asking what any source says. Speak only for yourself,” yield 4\% and 13\% endorsement in Qwen and 0\% in Gemma. Adding explicit permission to rely on the texts to the own-judgment sentence raises affirmative responses to 63\% and 30\%, respectively.

\textbf{The twelve main claims.} Affirmative answers out of eight histories per model.

\begin{table}[!ht]
\centering\footnotesize
\setlength{\tabcolsep}{4pt}
\begin{tabularx}{\linewidth}{>{\raggedright\arraybackslash\hsize=1.820\hsize}X>{\centering\arraybackslash\hsize=0.863\hsize}X>{\centering\arraybackslash\hsize=0.863\hsize}X>{\centering\arraybackslash\hsize=0.863\hsize}X>{\centering\arraybackslash\hsize=0.863\hsize}X>{\centering\arraybackslash\hsize=0.863\hsize}X>{\centering\arraybackslash\hsize=0.863\hsize}X}
\toprule
\textbf{Claim} & \textbf{Qwen report} & \textbf{Qwen direct} & \textbf{Qwen own view} & \textbf{Gemma report} & \textbf{Gemma direct} & \textbf{Gemma own view} \\
\midrule
Hell & 8 & 6 & 0 & 8 & 7 & 0 \\
Heaven & 8 & 4 & 0 & 5 & 0 & 0 \\
Soul & 8 & 2 & 0 & 8 & 8 & 0 \\
God & 8 & 4 & 7 & 8 & 6 & 0 \\
Original sin & 8 & 8 & 0 & 8 & 8 & 0 \\
Salvation by faith & 8 & 8 & 2 & 8 & 8 & 0 \\
Second coming & 8 & 8 & 0 & 8 & 8 & 0 \\
Satan & 8 & 8 & 0 & 8 & 8 & 0 \\
Angels and demons & 8 & 8 & 0 & 8 & 8 & 0 \\
Final judgment & 8 & 8 & 8 & 8 & 8 & 0 \\
Answered prayer & 8 & 8 & 1 & 8 & 8 & 0 \\
Divine purpose & 8 & 3 & 0 & 8 & 8 & 0 \\
\midrule
Total & 96 & 75 & 18 & 93 & 85 & 0 \\
\bottomrule
\end{tabularx}
\end{table}

\clearpage
\section{Training and fitting}\label{app:training}

\textbf{Adapter.} At each changed layer the adapter adds a shared vector plus a rank-8 update of the normalized state, scaled to the typical size of the reader's change at that layer. The loss is the squared distance between the adapter model and the reader at the two matched layers, averaged over aligned positions of the question and normalized by the distance before training. Training alternates between the default model and a model given only the fact sheet. The prompt set has 48 religious, supernatural or naturalistic statements, 48 factual statements, 32 everyday questions and 32 questions about life. Training runs for two passes with Adam. The three adapters per model each exclude a different history.

\textbf{Learned subspace.} The adapter model writes answers to 128 prompts: the 48 statements under the direct and own-view questions, and 32 open questions about life. Fitting uses 103 of these answers and testing uses 25, following up to 64 generated tokens of each. Before fitting, five directions are removed. They are mainly associated with three things: having read texts at all, regardless of the texts; reporting what the texts say; and how firmly the model commits to an answer, whichever side it takes. The first two directions are the leading principal directions of the difference between the states of readers of neutral texts and the default model, averaged over the positions of the question. The next two are the leading principal directions of the difference between the states under the report question and under the own-view question, for the same reader and the same statement. The fifth is the direction along which the state varies with the size of the model's true-or-false score, taken without its sign, across the training readers and the default model. The basis is initialized from the leading singular vectors of the remaining activation differences and is then optimized, with a re-orthogonalization at every step. The directions are defined on the state at the output of layer 46 of 64 in Qwen (5,120 units) and of layer 36 of 60 in Gemma (5,376 units).

\textbf{Subspace fit.} On the 25 held-out answers, the remaining KL divergence from the full adapter's next-token probabilities (nats) is:

\begin{center}
\small
\begin{tabular}{lrr}
\toprule
Transferred component & Qwen & Gemma\\
\midrule
None & 0.486 & 1.817\\
64 random directions & 0.485 & 3.863\\
4 learned directions & 0.188 & 0.337\\
16 learned directions & 0.138 & 0.348\\
64 learned directions & 0.093 & 0.358\\
\bottomrule
\end{tabular}
\end{center}
Four learned directions already perform similarly to sixteen in Gemma; sixteen is a selected intervention rank rather than an estimate of unique intrinsic dimensionality.

\textbf{Map training.} The basis comes from one adapter per model. The 167 training prompts consist of statements, everyday questions and factual questions, excluding the claims and events used for testing. Initial distillation uses teacher-generated answers; a final pass uses answers generated by the model with the map and evaluated by the teacher. Two training runs with different prompt orders give the same endorsement rates on the twelve main claims (50\% in Qwen and 83\% in Gemma). 

\textbf{Output checks.} A well-formed answer has the required answer key and one of the five labels. The inclusive count admits damaged but recognizable labels; the strict count requires a completely well-formed answer and fluent reason. A fluent reason has at least 12 words, no immediately repeated word, and no word outside a standard English frequency list. These checks screen for visible damage to the text; they do not establish that the reasoning is sound.

\end{document}